\documentclass[runningheads]{llncs}
\usepackage[T1]{fontenc}
\usepackage{cite}
\usepackage{booktabs}

\usepackage{newtxtext}       
\usepackage[varvw]{newtxmath}       

\usepackage{xcolor}
\usepackage{graphicx}
\usepackage{multirow}

\definecolor{lmcyan}{HTML}{00B8D4}     
\definecolor{lmmag}{HTML}{E0119D}      
\definecolor{tumgreen}{HTML}{4CAF00}   
\definecolor{foldyel}{HTML}{E6C200}    

\usepackage[table]{xcolor}
\usepackage{colortbl}
\definecolor{oursblue}{RGB}{225,240,255}

\begin{document}
\title{UDeLA: Uncertainty-Guided Deformation Learning Under Appearance Changes}

\author{Tonmoy Hossain\inst{1} \and
Juan Eugenio Iglesias\inst{1,2,3} \and
Miaomiao Zhang\inst{4}}
\authorrunning{T. Hossain et al.}

\institute{Harvard Medical School and Massachusetts General Hospital, Boston, MA, USA \and
Massachusetts Institute of Technology, Cambridge, MA, USA \and
University College London, London, UK \and
University of Virginia, Charlottesville, VA, USA}
\maketitle              
\begin{abstract}

Learning diffeomorphic deformations from image pairs assumes anatomical correspondence, an assumption violated by tumor growth, infiltration, and resection. Identifying regions of absent correspondence is itself uncertain due to ill-defined pathological boundaries, potentially inducing spurious deformations and compromising surrounding anatomical alignment. Existing methods either jointly estimate appearance and geometric changes without explicit correspondence guidance or rely on deterministic segmentations that disregard boundary uncertainty. \textit{We propose UDeLA, an uncertainty-guided framework for learning diffeomorphic deformations under substantial pathological appearance changes.} Within a unified probabilistic formulation, we first develop a dual-decoder architecture that jointly estimates pathological appearance uncertainty and uncertainty-conditioned velocity fields. Then we design a correspondence-aware regularizer that suppresses unreliable alignment and constrains local deformations through surrounding tissue motion. To facilitate learning under uncertain pathological boundaries, we develop an anatomy-aware generative model that simulates diverse lesion morphologies, associated mass effects, and boundary diffuseness for contrast-agnostic training. Experiments on BraTSReg demonstrate that UDeLA reduces peritumoral landmark errors by $4$--$21\%$ relative to VoxelMorph, DIRAC, and MetaMorph without folding, while synthesis-augmented training achieves the highest OOD anatomical Dice on both BraTSReg and BraTS.

\end{abstract}
\section{Introduction}

\begin{figure}[t]
    \centering
    \includegraphics[width=\linewidth]{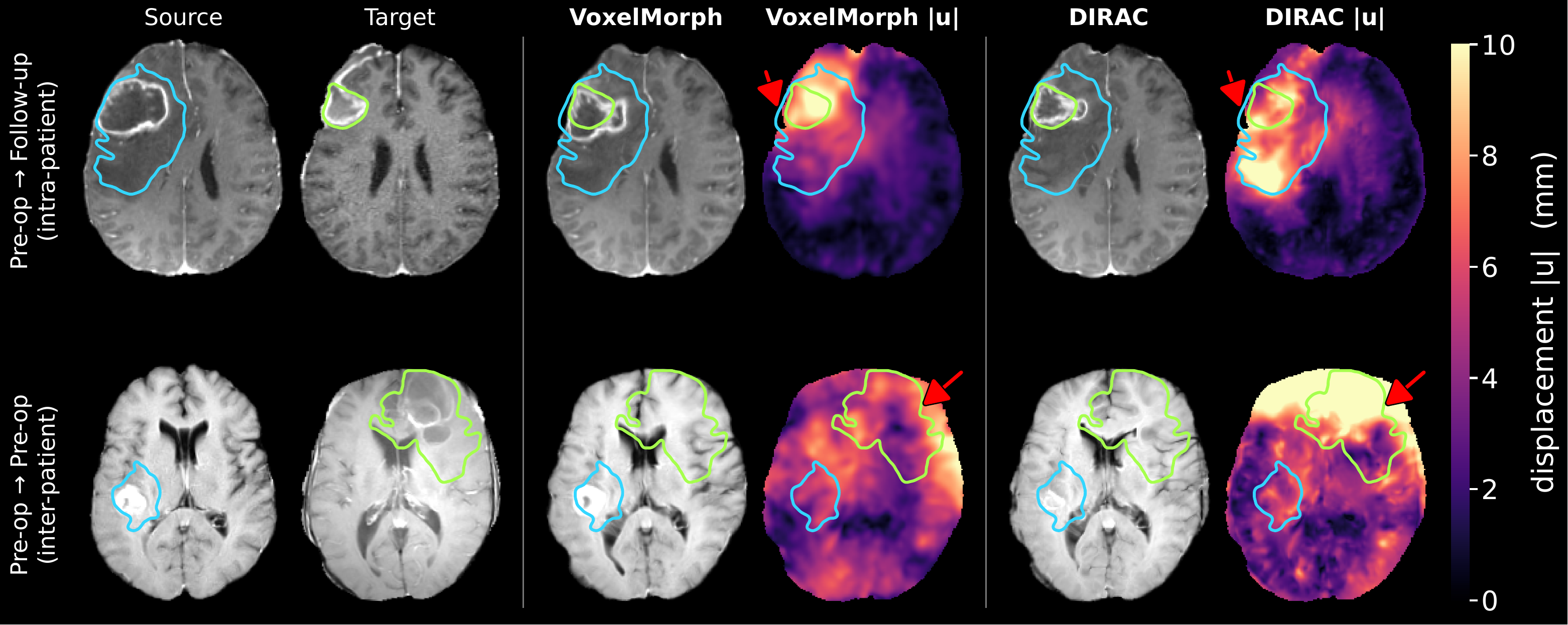}
    \caption{Deformation learning under pathological appearance changes. Top: pre-op $\rightarrow$ follow-up (intra-patient, BraTSReg); bottom: pre-op $\rightarrow$ pre-op (inter-patient). Cyan/green: source/target tumor. Both VoxelMorph and DIRAC produce large displacements $|u|$ within and around pathological regions (red arrows), illustrating the risk of erroneous deformation estimates when anatomical correspondence is absent.}
    \label{fig:introFig}
\end{figure}

Understanding anatomical differences across individuals and structural changes over time is fundamental to the quantitative assessment of disease progression, treatment response, and disease-associated morphological variability~\cite{bethlehem2022brain,baheti2026brain}. Deformation learning enables such analysis by establishing anatomical correspondence across images and quantifying tissue displacement and volumetric changes~\cite{beg2005computing,arsigny2006log,dalca2019unsupervised}. In many clinical applications, these transformations are required to be diffeomorphic (i.e., smooth and invertible with smooth inverses) to preserve anatomical topology~\cite{jayakumar2024tpie,hossain2025mgaug,hossain2025invariant}. Most existing models, however, assume anatomical correspondence throughout the image domain, an assumption violated by pathological appearance changes, such as tissue infiltration and surgical resection, that cannot be explained by diffeomorphic transformations alone~\cite{mok2022unsupervised,wang2023metamorph}.

Conventional deformation learning models seek to explain differences between images by minimizing image dissimilarity under spatial regularization~\cite{balakrishnan2019voxelmorph,chen2022transmorph}. In the presence of pathological appearance changes, these objectives may reduce image dissimilarity by deforming tissue for which no anatomical counterpart exists. Fig.~\ref{fig:introFig} illustrates this problem across two clinically relevant scenarios: (i) \textit{longitudinal monitoring} of disease progression with evolving lesions and (ii) \textit{population-based morphometric studies} involving subjects with distinct lesions. Erroneous deformation estimates within pathological regions may propagate into surrounding anatomy through spatial regularization, compromising anatomical correspondence and biasing subsequent morphometric measurements.

To prevent pathological appearance changes from driving deformation estimates, existing approaches employ segmentation-based masking~\cite{brett2001spatial,wang2023metamorph}, implicit identification of absent correspondences through deformation consistency~\cite{mok2022unsupervised}, or joint estimation of appearance changes and geometric transformations within metamorphic frameworks~\cite{wang2023metamorph}. However, the spatial extent of absent correspondence is inherently uncertain due to heterogeneous lesion appearance, diffuse infiltration, and ambiguous pathological boundaries~\cite{han2018patient}. Errors in pathological delineation can therefore propagate directly into deformation estimation, while excluding regions of absent correspondence from alignment leaves their local deformation underdetermined~\cite{andresen2022deep}. Learning under such uncertainty is further challenged by the limited availability of imaging cohorts with both anatomical and lesion annotations, which do not explicitly characterize pathological boundary uncertainty. These limitations motivate joint probabilistic modeling of anatomical correspondence and deformation, uncertainty-guided spatial regularization, and a synthesis strategy that captures variability in lesion morphology, boundary diffuseness, associated mass effects, and MRI appearance.

In this paper, we introduce UDeLA, an uncertainty-guided probabilistic framework for learning diffeomorphic deformations under pathological appearance changes. Our framework explicitly accounts for uncertainty in the spatial extent of pathological regions to guide anatomical alignment and deformation regularization. Our technical contributions are threefold:
\begin{itemize}
    \item Develop a unified probabilistic formulation and a dual-decoder architecture for jointly estimating pathological appearance uncertainty and uncertainty-conditioned velocity fields.

    \item Design a correspondence-aware regularization scheme that suppresses unreliable alignment and constrains local deformations through the propagation of surrounding tissue motion.

    \item Introduce an anatomy-aware generative model that simulates diverse lesion morphologies, associated mass effects, and varying degrees of boundary ambiguity for contrast-agnostic deformation learning.
\end{itemize}

We evaluate the proposed framework on landmark-based correspondence estimation and anatomical alignment using the BraTS-Reg and BraTS datasets, respectively. 

\section{Our Method: Uncertainty-Guided Deformation Learning}
\begin{figure}[!h]
    \centering
    \includegraphics[width=0.9\linewidth]{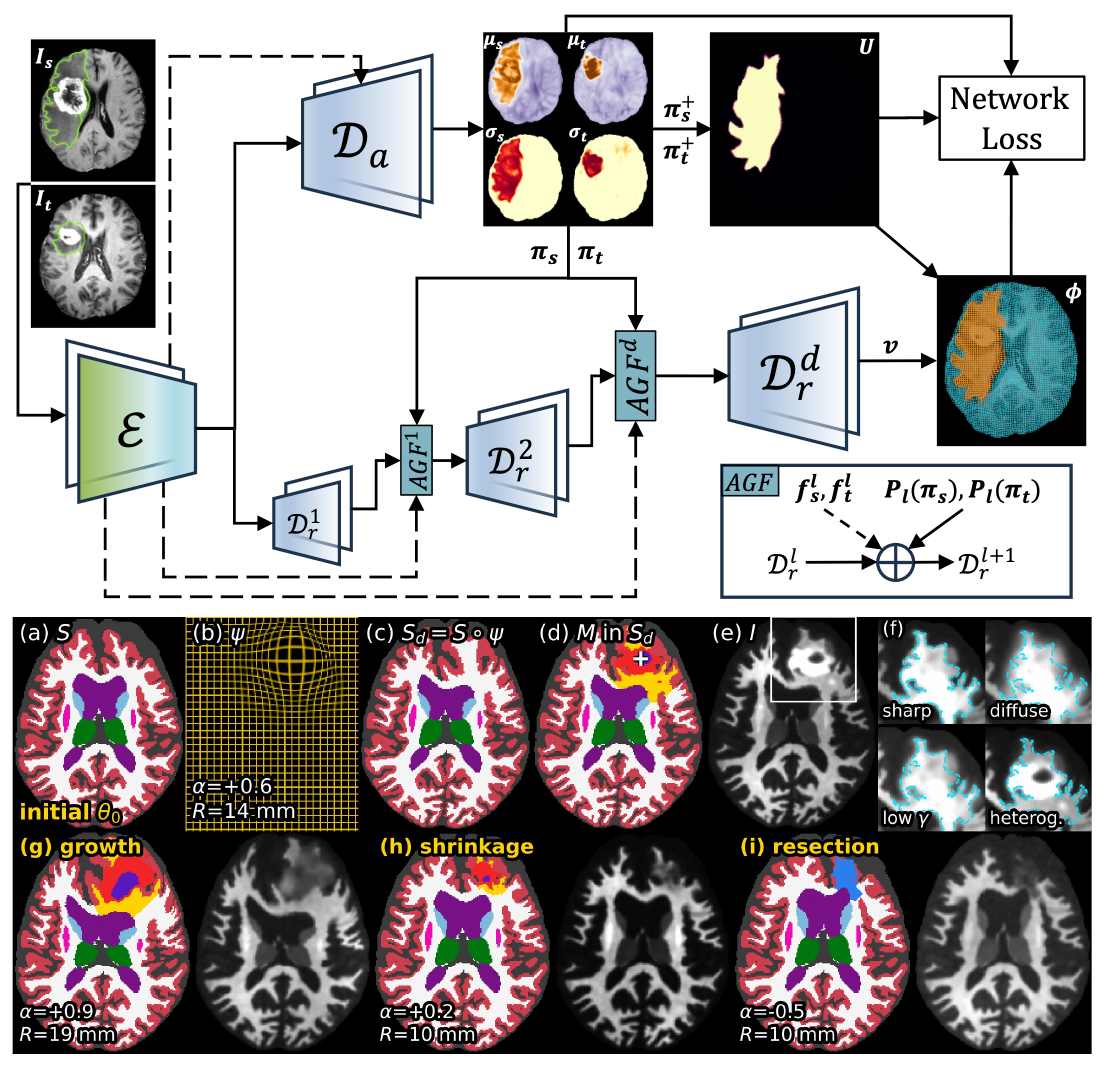}
    \caption{\textbf{Top: UDeLA.} Shared encoder $\mathcal{E}$ (dashed: skips); $\mathcal{D}_a$ predicts logit mean $\mu_k$ and std.\ $\sigma_k$, $k\in\{s,t\}$; $\pi_k$ (Eq.~4) conditions $\mathcal{D}_r$ via appearance-guided fusion (AGF, $\oplus$: concatenation of upsampled decoder features, $\mathbf{f}^{(l)}_k$ and $\mathcal{P}_l(\pi_k)$); $\pi^+_k$ (Eq.~6) forms the exclusion field $U$ (Eq.~7); $U$ gates the velocity $\mathbf{v}$ (Eqs.~8--9), giving $\phi=\exp(\mathbf{v}_{\mathrm{eff}})$ (orange grid: inside $U$, motion inherited from surrounding tissue). \textbf{Bottom: anatomy-aware synthesis.} (a)~Label map $S$. (b)~Lesion-induced transformation $\psi=\exp(\mathbf{v}_m)$ with mass-effect magnitude $\alpha$ and radius $R$. (c)~Deformed anatomy $S_d=S\circ\psi$. (d)~Lesion mask $M$ in $S_d$ (+: center $\mathbf{c}$). (e)~Synthesized MRI $I$ (box: zoom in (f)). (f)~Appearance variants: sharp, diffuse ($\delta$), low contrast ($\gamma$), heterogeneous. (g--i)~Follow-ups $\boldsymbol{\theta}_1\sim p(\boldsymbol{\theta}_1|\boldsymbol{\theta}_0,S)$ at the same location: growth, shrinkage, resection. }
    \label{fig:model}
\end{figure}

This section introduces UDeLA, an uncertainty-guided probabilistic framework for learning diffeomorphic deformations under pathological appearance changes. Our model features two key components: (i) a probabilistic framework for jointly estimating pathological appearance variations and anatomical deformations (Sec.~\ref{sec:prob_model}), with an incorporated uncertainty-guided mechanism to establish reliable anatomical correspondences and construct diffeomorphic transformations (Sec.~\ref{sec:learning}); and (ii) an anatomy-aware generative model (Sec.~\ref{sec:synth}) that synthesizes diverse pathological conditions and their associated appearance changes to augment the training data; hence improving the robustness of pathological appearance modeling. An overview of the proposed UDeLA framework is illustrated in Fig.~\ref{fig:model}.

\subsection{Joint Probabilistic Modeling of Appearance and Deformation}
\label{sec:prob_model}
Given a source and target image pair $(I_s,I_t)$ defined on $\Omega\subset\mathbb{R}^3$, we jointly model anatomical deformation and pathological appearance changes. We parameterize deformation using a stationary velocity field (SVF) $\mathbf{v}:\Omega\rightarrow\mathbb{R}^3$ and introduce image-specific latent binary fields $M_k:\Omega\rightarrow\{0,1\}$, $k\in\{s,t\}$, indicating pathological regions of potentially absent correspondence. Let $M=(M_s,M_t)$ and $(X_s,X_t)$ denote the latent field pair and image representations for evaluating anatomical agreement, respectively. Assuming the joint prior is independent of $X_s$, we formulate the posterior as
\begin{equation}
    p(\mathbf{v},M\mid X_s,X_t)\propto
    \underbrace{p(X_t\mid X_s,\mathbf{v},M)}_{\text{likelihood}}
    \underbrace{p(\mathbf{v}\mid M)}_{\text{def. prior}}
    \underbrace{p(M)}_{\text{app. prior}}.
\end{equation}
Given an initial transformation $\phi_0=\exp(\mathbf{v})$, we define the correspondence exclusion field $C=1-(1-M_t)(1-M_s\circ\phi_0)$. The final transformation is $\phi=\exp(\mathbf{v}_{\mathrm{eff}})$, where $\mathbf{v}_{\mathrm{eff}}$ denotes the correspondence-conditioned effective velocity field (Sec.~\ref{sec:learning}). Assuming voxel-wise correspondence factors, we approximate the likelihood as
\begin{equation}
    p(X_t\mid X_s,\mathbf{v},M)\approx
    \prod_{\mathbf{x}\in\Omega}
    p(X_t(\mathbf{x})\mid(X_s\circ\phi)(\mathbf{x}))^{1-C(\mathbf{x})}
    p_0(X_t(\mathbf{x}))^{C(\mathbf{x})},
\end{equation}
where $p_0$ is independent of anatomical agreement. We associate the pathology-conditioned deformation prior with a quadratic spatial-gradient energy
\begin{equation}
    E_{\mathrm{def}}(\mathbf{v},M)=
    \lambda_{\mathrm{def}}\langle\|\nabla\mathbf{v}_{\mathrm{eff}}\|_2^2\rangle,
\end{equation}
where $\lambda_{\mathrm{def}}$ controls spatial regularity and $\langle\cdot\rangle$ denotes spatial averaging. To discourage excessive correspondence exclusion, we impose a factorized Bernoulli appearance prior $p(M)=\prod_{k\in\{s,t\}}\prod_{\mathbf{x}\in\Omega}\mathrm{Bern}(M_k(\mathbf{x});\pi_0)$, where $\pi_0\ll1$.

To estimate the underlying distributions, we develop a network that comprises a shared encoder $\mathcal{E}$, an appearance decoder $\mathcal{D}_a$, and a deformation decoder $\mathcal{D}_r$. The encoder extracts multiscale features $\{\mathbf{f}_k^{(l)}\}_{l=0}^{L-1}=\mathcal{E}(I_k)$, where $L$ denotes the number of resolution levels.

\paragraph{- Probabilistic appearance modeling.}
To represent uncertainty in pathological extent, $\mathcal{D}_a$ predicts voxel-wise Gaussian distributions over pathology logits, $h_k(\mathbf{x})\sim\mathcal{N}(\mu_k(\mathbf{x}),\exp(a_k(\mathbf{x})))$, where $\mu_k$ and $a_k$ denote the mean and log-variance, with $a_k$ clipped to $[-8,8]$ for numerical stability. Under the conditional Bernoulli model $p(M_k(\mathbf{x})=1\mid h_k(\mathbf{x}))=\sigma(h_k(\mathbf{x}))$, the marginal pathology probability is approximated as
\begin{equation}
    \pi_k(\mathbf{x})=\mathbb{E}_{h_k}[\sigma(h_k(\mathbf{x}))]
    \approx\sigma\left(
    \frac{\mu_k(\mathbf{x})}
    {\sqrt{1+\frac{\pi}{8}\exp(a_k(\mathbf{x}))}}
    \right),
\end{equation}
where $\sigma(\cdot)$ denotes the sigmoid function.

\paragraph{- Appearance-conditioned velocity modeling.}
We condition deformation estimation on pathological appearance through appearance-guided fusion (AGF; Fig.~\ref{fig:model}), concatenating upsampled decoder features with augmented skip connections $\mathbf{g}^{(l)}=[\mathbf{f}_s^{(l)},\mathbf{f}_t^{(l)},\mathcal{P}_l(\pi_s),\mathcal{P}_l(\pi_t)]$, where $\mathcal{P}_l$ denotes average pooling to resolution level $l$. Starting from the concatenated bottleneck features, $\mathcal{D}_r$ predicts a velocity mean $\boldsymbol{\mu}_v$ and log-scale $\mathbf{b}_v$ at half resolution. We introduce spatially correlated velocity variability through reparameterization,
\begin{equation}
    \mathbf{v}=\boldsymbol{\mu}_v+
    \exp(\mathbf{b}_v)\odot\mathcal{U}_{\mathrm{tril}}(\boldsymbol{\epsilon}),
    \quad\boldsymbol{\epsilon}\sim\mathcal{N}(\mathbf{0},\mathbf{I}),
\end{equation}
where $\boldsymbol{\epsilon}$ is sampled on a grid four times coarser than the velocity grid along each spatial dimension, and $\mathcal{U}_{\mathrm{tril}}$ denotes trilinear upsampling. At inference, we use $\mathbf{v}=\boldsymbol{\mu}_v$.

\subsection{Uncertainty-Guided Correspondence and Deformation}
\label{sec:learning}
While the marginal pathology probabilities inform velocity estimation, correspondence exclusion should account for uncertain pathological boundaries. To reduce the risk of enforcing erroneous correspondence, we transform an upper quantile of the Gaussian logit distribution into a conservative pathology probability,
\begin{equation}
    \pi_k^{+}(\mathbf{x})=
    \sigma\left(\mu_k(\mathbf{x})+
    \kappa\exp(a_k(\mathbf{x})/2)\right),
\end{equation}
where $\kappa>0$ controls uncertainty-dependent exclusion. We define a continuous counterpart of $C$ in the target space as
\begin{equation}
    U=1-(1-\pi_t^{+})(1-\pi_s^{+}\circ\phi_0),
\end{equation}
where $1-U$ serves as an uncertainty-guided weight for anatomical correspondence.

\paragraph{- Correspondence-conditioned deformation construction.}
Downweighting unreliable anatomical correspondence reduces erroneous alignment constraints but leaves local deformation underdetermined. Rather than relying solely on spatial regularization, we constrain motion within these regions using velocity estimates from surrounding preserved anatomy. Let $U_h$ denote the downsampled and Gaussian-smoothed exclusion field at the velocity resolution. We estimate neighboring motion through normalized convolution,
\begin{equation}
    \mathbf{v}_g=
    \frac{G_{\sigma_g}*[(1-U_h)\mathbf{v}]}
    {G_{\sigma_g}*(1-U_h)+\epsilon},
\end{equation}
where $G_{\sigma_g}$ is a Gaussian kernel controlling the spatial extent of motion propagation and $\epsilon$ ensures numerical stability. We construct the effective velocity field as
\begin{equation}
    \mathbf{v}_{\mathrm{eff}}=
    (1-U_h)\mathbf{v}+U_h\mathbf{v}_g,
\end{equation}
thereby transitioning from locally estimated velocities to surrounding anatomical motion as correspondence reliability decreases. Integrating $\mathbf{v}_{\mathrm{eff}}$ through scaling and squaring yields the diffeomorphic transformation $\phi=\exp(\mathbf{v}_{\mathrm{eff}})$ from target to source coordinates. For both $\phi_0$ and $\phi$, integration is performed at half resolution, followed by trilinear displacement upsampling with voxel-unit rescaling.

\section{Anatomy-Aware Synthesis of Pathological Image Pairs}
\label{sec:synth}

To improve the robustness of uncertainty-guided deformation learning, we develop an anatomy-aware generative model that simulates pathological changes in brain anatomy and their potentially ambiguous manifestation in MRI. Given an anatomical label map $S$, we generate
\begin{equation}
    (I,S_d,M,\psi)=\mathcal{G}(S,\boldsymbol{\theta},\boldsymbol{\eta}),
    \quad \boldsymbol{\theta}\sim p(\boldsymbol{\theta}\mid S),
\end{equation}
where $\boldsymbol{\theta}$ parameterizes lesion location, morphology, infiltration, and mass effect, and $\boldsymbol{\eta}$ controls tissue and lesion intensities, boundary diffuseness, and acquisition variability. The generator produces a synthesized MRI $I$, deformed anatomical label map $S_d$, pathological mask $M$, and lesion-induced transformation $\psi$. We first construct the underlying pathological anatomy (Sec.~\ref{sec:path_anatomy}), simulate its MRI appearance (Sec.~\ref{sec:path_appearance}), and generate image pairs with known pathological extent under varying degrees of appearance ambiguity (Sec.~\ref{sec:path_pairs}).

\subsection{Pathological Anatomy Synthesis}
\label{sec:path_anatomy}

\paragraph{Lesion-induced deformation.}
To simulate mass effects associated with lesion growth and postoperative collapse~\cite{mohamed2005finite,hogea2007modeling}, we sample a characteristic lesion radius $R$, a center $\mathbf{c}$ conditioned on anatomical location and tissue depth, and a signed mass-effect magnitude $\alpha$. We construct a radial stationary velocity field (SVF)
\begin{equation}
    \mathbf{v}_m(\mathbf{x}) =
    -\frac{\alpha R}{\sigma}w_d(\mathbf{x})(\mathbf{x}-\mathbf{c})
    \exp\left(\frac{1}{2}-\frac{\|\mathbf{x}-\mathbf{c}\|_2^2}{2\sigma^2}\right),
\end{equation}
where $\sigma$ is proportional to $R$ and controls the spatial extent of the mass effect. The untapered velocity magnitude peaks at $|\alpha|R$ at a radial distance $\sigma$ from the lesion center and decays beyond it, while $w_d=\mathrm{clip}((G_2*d_b)/10,0,1)$ attenuates motion near the brain boundary, where $d_b$ denotes tissue depth. Under the backward transformation convention, positive and negative $\alpha$ induce tissue expansion and collapse, respectively. Integrating the SVF yields $\psi=\exp(\mathbf{v}_m)$ and the deformed anatomical label map $S_d=S\circ\psi$.

\paragraph{Lesion morphology.}
Within the deformed anatomy $S_d$, we construct an irregular lesion core using an ellipsoidal distance $r_e(\mathbf{x})=\|\mathbf{D}_e^{-1}\mathbf{Q}^{\top}(\mathbf{x}-\mathbf{c})\|_2$, where $\mathbf{Q}$ and $\mathbf{D}_e$ determine lesion orientation and elongation, respectively. The core is defined as
\begin{equation}
    M_c(\mathbf{x})=\mathbb{1}[r_e(\mathbf{x})<Rh(\mathbf{x})]B_d(\mathbf{x}),
\end{equation}
where $B_d$ denotes the deformed brain foreground and $h=\mathrm{clip}(1+a_1\xi_{R/3}+a_2\xi_{R/8},0.4,2)$ introduces multiscale boundary irregularity through spatially correlated random fields $\xi_\sigma$, with $a_1$ and $a_2$ controlling perturbation magnitudes. To account for preferential glioma infiltration along white matter~\cite{swanson2000quantitative}, we extend the core using a white-matter-constrained geodesic distance $d_{\mathrm{WM}}(\mathbf{x},M_c)$. The peripheral lesion region is defined as $M_e(\mathbf{x})=\mathbb{1}[0<d_{\mathrm{WM}}(\mathbf{x},M_c)\leq\ell(\mathbf{x})]$, where $\ell$ is obtained by spatially perturbing a radius-dependent infiltration extent. From $M_c\cup M_e$, we retain the connected component containing $\mathbf{c}$ and fill enclosed holes to obtain the pathological mask $M$. To support heterogeneous lesion appearances, we optionally construct an eccentric necrotic subregion $M_n\subset M_c$, preserving a surrounding rim of non-necrotic tissue.

\subsection{Pathological Appearance Synthesis}
\label{sec:path_appearance}

Diffuse tissue infiltration and heterogeneous lesion composition complicate the identification of pathological extent in MRI~\cite{kelly1987stereotactic,prastawa2009simulation}. Given the synthesized pathological anatomy $(S_d,M)$, we generate an anatomical image $I_a(\mathbf{x})=\mu_{S_d(\mathbf{x})}$ by sampling foreground tissue intensities $\mu_k\sim\mathcal{U}(0,1)$, sharing intensities across bilateral homologous structures and enforcing $|\mu_{\mathrm{WM}}-\mu_{\mathrm{CSF}}|>0.3$. To control lesion conspicuity across MRI contrasts, we parameterize candidate lesion intensities as
\begin{equation}
    \mu_p=\mu_{\mathrm{WM}}+
    \gamma(q-\mu_{\mathrm{WM}}),
    \quad q\sim\mathcal{U}(0,1.3),
\end{equation}
where $\gamma$ controls lesion contrast relative to white matter. We select candidates satisfying $\min_{k\in\mathcal{N}}|\mu_p-\mu_k|\geq 0.4\gamma|\mu_{\mathrm{CSF}}-\mu_{\mathrm{WM}}|$, where $\mathcal{N}$ comprises white matter, cortical gray matter, and tissues surrounding the lesion. Smaller values of $\gamma$ permit lower lesion-to-tissue contrast.

To model ambiguous pathological boundaries, we introduce spatially varying intensity mixing:
\begin{equation}
    I_p(\mathbf{x})=(1-w_b(\mathbf{x}))I_a(\mathbf{x})
    +w_b(\mathbf{x})\mu_pT(\mathbf{x}),
    \quad w_b=B_d(G_{\sigma_b}*M),
\end{equation}
where $T$ is a spatially correlated multiplicative texture field and $\sigma_b=\sigma_0+\delta\min(3,0.25R)$ controls boundary diffuseness through $\delta\in[0,1]$. For heterogeneous lesions, we incorporate peripheral edema, lesion core, and necrosis with distinct intensity distributions. Edema is modeled through a spatially decaying mixing weight $w_e=M_e[1-d_{\mathrm{WM}}/\max(\ell,1)]_+^{0.5+2.5\delta}$, smoothed to produce gradual transitions into surrounding tissue. Edema and necrotic intensities are sampled along the white matter--CSF intensity axis, with sharper core and necrotic boundaries and fluid-like intensities for postoperative cavities. We randomly sample boundary diffuseness and occasionally reduce lesion contrast within diffuse configurations to generate ambiguous pathological appearances while retaining the underlying masks for supervision. Finally, we apply randomized intensity perturbations, bias fields, noise, and anisotropic Gaussian blurring~\cite{billot2023synthseg}, with percentile-based intensity normalization to $[0,1]$, yielding the synthesized MRI $I$.

\subsection{Pathological Image Pair Construction}
\label{sec:path_pairs}

We construct intra- and inter-subject image pairs to capture longitudinal pathological changes and inter-subject anatomical variability, respectively. For intra-subject pairs, we sample an initial pathological configuration $\boldsymbol{\theta}_0$ and condition the follow-up configuration on it, $\boldsymbol{\theta}_1\sim p(\boldsymbol{\theta}_1\mid\boldsymbol{\theta}_0,S)$, preserving lesion location while varying its size, infiltration extent, and mass effect to simulate growth, resection, and postoperative collapse. Inter-subject pairs are generated from distinct anatomical label maps with independently sampled pathological configurations, including lesion-free anatomy. Independently sampled smooth transformations introduce additional geometric variability, while tissue intensity parameters are either shared or independently sampled between images to simulate unimodal and multimodal pairs. The resulting pairs $(I_s,S_s,M_s)$ and $(I_t,S_t,M_t)$ provide anatomical and pathological supervision for contrast-agnostic, uncertainty-guided deformation learning.

\section{Learning with Real and Synthesized Image Pairs}
\label{sec:loss}
The proposed framework supports learning from real image pairs using image intensities $(X_s,X_t)=(I_s,I_t)$ and synthesized pairs using anatomical label maps $(X_s,X_t)=(S_s,S_t)$, with appearance supervision from pathological masks in both settings. Let $\theta_e$, $\theta_a$, and $\theta_r$ denote the parameters of the shared encoder, appearance decoder, and deformation decoder, respectively. We jointly optimize the network through $\mathcal{L}=\mathcal{L}_{\mathrm{def}}(\theta_e,\theta_r)+\mathcal{L}_{\mathrm{app}}(\theta_e,\theta_a)$. An overview of UDeLA with our proposed generator is depicted in Fig.~\ref{fig:model}.

\paragraph{Deformation objective.}
Motivated by the correspondence-dependent likelihood and deformation prior in Sec.~\ref{sec:prob_model}, we optimize a correspondence-weighted dissimilarity and regularize the effective velocity field. To discourage collapse of the velocity distribution, we additionally encourage velocity variability in regions of reliable correspondence:
\begin{equation}
    \mathcal{L}_{\mathrm{def}}=
    \mathcal{L}_{\mathrm{sim}}^{W}(X_s\circ\phi,X_t)
    +\lambda_{\mathrm{def}}\langle\|\nabla\mathbf{v}_{\mathrm{eff}}\|_2^2\rangle
    -\lambda_{\mathrm{var}}\langle(1-U_h)\mathbf{b}_v\rangle,
\end{equation}
where $\mathcal{L}_{\mathrm{sim}}^{W}$ denotes a correspondence-weighted dissimilarity. For both real and synthesized pairs, we use $W=1-U$, employing $1-\mathrm{LNCC}$ (local normalized cross-correlation) within the brain for real pairs and soft Dice loss on anatomical label maps for synthesized pairs. The weights $\lambda_{\mathrm{def}}$ and $\lambda_{\mathrm{var}}$ control spatial regularization and velocity variability, respectively.

\paragraph{Appearance objective.}
We optimize the marginal pathology probabilities under the Bernoulli appearance prior through
\begin{equation}
    \mathcal{L}_{\mathrm{app}}=
    \lambda_{\mathrm{obs}}\mathcal{L}_{\mathrm{obs}}+
    \lambda_{\mathrm{KL}}\sum_{k\in\{s,t\}}
    \left\langle D_{\mathrm{KL}}\left(
    \mathrm{Bern}(\pi_k)\,\|\,\mathrm{Bern}(\pi_0)
    \right)\right\rangle,
\end{equation}
where $\lambda_{\mathrm{obs}}$ and $\lambda_{\mathrm{KL}}$ weight appearance estimation and prior regularization, respectively. For both real and synthesized pairs, we define $\mathcal{L}_{\mathrm{obs}}=\sum_{k\in\{s,t\}}[\mathcal{L}_{\mathrm{BCE}}(\pi_k,\bar{M}_k)+\mathcal{L}_{\mathrm{Dice}}(\pi_k,\bar{M}_k)]$, where $\bar{M}_k$ denotes the reference pathological mask, and $\mathcal{L}_{\mathrm{BCE}}$ and $\mathcal{L}_{\mathrm{Dice}}$ are binary cross-entropy and soft Dice losses.

During optimization, we stop gradients from $\mathcal{L}_{\mathrm{def}}$ through the pathology predictions and correspondence exclusion fields, preventing direct manipulation of correspondence estimates by the deformation objective.

\section{Experimental Evaluation}

\subsection{Datasets and Implementation Details}
\label{sec:data}

\noindent{\textbf{Real data.}} We use T1ce MRIs from BraTSReg~\cite{baheti2026brain} for real-data training and evaluation. The dataset comprises $140$ longitudinal pre-operative and follow-up MRI pairs with expert-annotated anatomical landmarks. We perform five-fold cross-validation with subject-level training, validation, and test splits of $70/10/20$, respectively. To assess out-of-distribution (OOD) generalization, we additionally utilize BraTS 2020~\cite{menze2014multimodal} and held-out BraTSReg subjects for inter-subject alignment. Tumor masks are obtained using pretrained MONAI~\cite{cardoso2022monai} for BraTSReg and provided annotations for BraTS 2020, while anatomical label maps are obtained using SuperSynth~\cite{billot2023synthseg,iglesias2023synthsr}.

\noindent{\textbf{Synthetic data.}} We use anatomical label maps of 331 subjects from ADNI3~\cite{weiner2017alzheimer}, obtained using SynthSeg~\cite{billot2023synthseg}, to generate pathological image pairs (Sec.~\ref{sec:synth}). We incorporate synthesized pathological pairs into real-data training to assess the benefit of pathology-aware synthesis for generalization beyond the training distribution.

We implement UDeLA in PyTorch using a five-level shared encoder with channels $\{16,32,64,128,256\}$. Velocity fields are estimated at half resolution and integrated using seven scaling-and-squaring steps. We train using AdamW for 50K iterations on real pairs and 100K iterations with synthesis-augmented training, sampling real and synthesized pairs with equal probability, using an initial learning rate of $10^{-4}$, cosine decay, and a batch size of 1. We set $\lambda_{\mathrm{var}}=0.01$, $\lambda_{\mathrm{obs}}=1$, $\lambda_{\mathrm{KL}}=0.01$, $\pi_0=0.05$, and $\kappa=1.64$, with $\lambda_{\mathrm{def}}=1$ and $0.1$ for real and synthesized pairs, respectively. We use a $9^3$-voxel LNCC window and Gaussian kernel standard deviations of 15 and 1 voxels at half resolution for motion propagation and exclusion-field smoothing, respectively. For the first 5K iterations, we disable correspondence-conditioned velocity construction for real pairs and use generated masks for correspondence exclusion in synthesized pairs.

\subsection{Experiments}

\noindent{\textbf{Anatomical correspondence under pathological appearance changes.}} To evaluate whether uncertainty-guided deformation learning improves anatomical correspondence near pathological regions while preserving deformation regularity, we compare UDeLA with VoxelMorph~\cite{balakrishnan2019voxelmorph}, DIRAC~\cite{mok2022unsupervised}, and MetaMorph~\cite{wang2023metamorph} (SVF variant) on longitudinal BraTSReg pairs (Table~\ref{tab:registration}). All methods are trained on real image pairs and evaluated in both transformation directions, using affine alignment as a reference. We report median landmark errors over all landmarks and within $15$\,mm of the pathology, landmark robustness (fraction of landmarks with reduced error relative to their initial positions), and folding (percentage and number of brain voxels with $\det J_\phi\leq 0$).

\noindent{\textbf{Generalization through pathology-aware synthesis.}} To assess whether the proposed generative model improves generalization beyond the pathological and anatomical variability represented in real training data, we compare real-data training with training augmented by synthesized pathological pairs for UDeLA, VoxelMorph, and MetaMorph (Table~\ref{tab:synthesis}). We consider three settings: (i) longitudinal alignment on BraTSReg, (ii) OOD inter-subject alignment among held-out BraTSReg subjects, and (iii) OOD inter-subject alignment on $20$ BraTS 2020 subjects with non-enhancing lower-grade gliomas, yielding $380$ directed pairs. We report landmark error where available, mean anatomical Dice outside the tumor union dilated by $2$\,mm, and folding.

For fair comparison, we evaluate all methods across five cross-validation folds and report mean performance, with standard deviations where indicated. Statistical significance is assessed using two-sided paired Wilcoxon signed-rank tests.

\noindent{\textbf{Qualitative analysis.}} To examine deformation behavior near pathological regions, we visualize peritumoral landmark alignment and corresponding log-Jacobian determinant maps within identical spatial windows across methods (Fig.~\ref{fig:landmarks}). This analysis illustrates how improved anatomical correspondence is achieved while maintaining spatially coherent deformations and avoiding local folding.

\subsection{Results}
Table~\ref{tab:registration} demonstrates the effectiveness of UDeLA trained exclusively on real pairs under longitudinal pathological appearance changes. UDeLA achieves the lowest overall ($1.90$\,mm) and peritumoral ($2.63$\,mm) landmark errors, reducing the latter by $4.4$--$20.8\%$ relative to competing methods ($p<0.01$), without folding. In contrast, VoxelMorph, DIRAC, and MetaMorph produce $272$, $2684$, and $127$ folded voxels on average, respectively. These results highlight the benefit of suppressing unreliable correspondences and propagating surrounding tissue motion to improve alignment while preserving deformation regularity.

\begin{table}[htbp]
\centering
\caption{Longitudinal anatomical correspondence on BraTSReg using T1ce MRI pairs in both directions. Results are reported as mean $\pm$ standard deviation across five folds. MAE: median absolute landmark error per transformation, evaluated over all landmarks and within $15$\,mm of the pathology. Robustness: fraction of landmarks with reduced error relative to their initial positions. Folding: percentage and number of brain voxels with $\det J_\phi\leq 0$. Best results among deformable methods are in bold; $\dagger$ indicates $p<0.01$ against all baselines (two-sided paired Wilcoxon signed-rank test).}

\label{tab:registration}
\setlength{\tabcolsep}{3pt}
\resizebox{\linewidth}{!}{%
\begin{tabular}{l ccc cc}
\toprule
& \multicolumn{3}{c}{Landmarks} & \multicolumn{2}{c}{Folding $\downarrow$} \\
\cmidrule(lr){2-4}\cmidrule(lr){5-6}
Method & MAE (mm) $\downarrow$ & Peritumoral MAE (mm) $\downarrow$ & Robust. $\uparrow$ & \% & \#voxels \\
\midrule
Affine (initial) & $2.72 \pm 0.27$ & $4.02 \pm 0.43$ & $0.73 \pm 0.04$ & $0.00 \pm 0.00$ & $0.0 \pm 0.0$ \\
\midrule
VoxelMorph & $1.94 \pm 0.18$ & $2.75 \pm 0.31$ & $0.78 \pm 0.03$ & $0.01 \pm 0.02$ & $272.2 \pm 540.6$ \\
DIRAC & $2.06 \pm 0.29$ & $3.00 \pm 0.59$ & $0.77 \pm 0.05$ & $0.18 \pm 0.03$ & $2684.1 \pm 466.7$ \\
MetaMorph & $2.17 \pm 0.32$ & $3.32 \pm 0.37$ & $0.77 \pm 0.05$ & $0.01 \pm 0.00$ & $126.9 \pm 106.3$ \\

\rowcolor{oursblue} UDeLA & $\mathbf{1.90 \pm 0.18}$ & $\mathbf{2.63 \pm 0.25}^\dagger$ & $\mathbf{0.79 \pm 0.05}$ & $\mathbf{0.00 \pm 0.00}$ & $\mathbf{0.0 \pm 0.0}$ \\
\bottomrule
\end{tabular}}
\end{table}

Table~\ref{tab:synthesis} highlights the benefit of augmenting real training data with synthesized pathological pairs. Across all three models, OOD anatomical Dice improves by $0.7$--$1.6$ percentage points ($p<0.05$), demonstrating benefits beyond the proposed architecture. UDeLA achieves the highest OOD Dice on both BraTSReg ($0.755$) and BraTS 2020 ($0.726$), with negligible folding. For longitudinal alignment, UDeLA improves Dice from $0.834$ to $0.842$ ($p<0.05$) while achieving the lowest landmark error ($1.88$\,mm).

\newcommand{\sd}[1]{{\scriptsize$\pm$#1}}
\newcommand{\hd}[2]{\shortstack{\textbf{#1}\\[-1pt]{\scriptsize #2}}}
\newcommand{\sep}{\arrayrulecolor{black!25}\midrule\arrayrulecolor{black}}
\begin{table}[t]
\centering
\caption{Anatomical correspondence using real-only and synthesis-augmented (+\,synth) training, evaluated on T1ce MRI pairs. Evaluation includes longitudinal BraTSReg pairs (ID), inter-subject BraTSReg pairs (OOD), and $380$ directed inter-subject pairs from $20$ non-enhancing lower-grade glioma subjects in BraTS 2020 (OOD). MAE: median absolute landmark error (mm); Dice: mean anatomical Dice outside the tumor union dilated by $2$\,mm; Fold: mean number of voxels with $\det J_\phi\leq0$. $^\dagger$: significant improvement over real-only training (paired Wilcoxon, $p<0.05$).}
\label{tab:synthesis}
\footnotesize\setlength{\tabcolsep}{2.5pt}
\begin{tabular}{l cc @{\hspace{8pt}} cc @{\hspace{8pt}} cc}
\toprule
 & \multicolumn{2}{c}{\hd{BraTSReg}{longitudinal (ID)}} & \multicolumn{2}{c}{\hd{BraTSReg}{inter-subject (OOD)}} & \multicolumn{2}{c}{\hd{BraTS}{inter-subject (OOD)}} \\
\cmidrule(lr){2-3}\cmidrule(lr){4-5}\cmidrule(lr){6-7}
Method & MAE $\downarrow$ & Dice $\uparrow$ & Dice $\uparrow$ & Fold $\downarrow$ & Dice $\uparrow$ & Fold $\downarrow$ \\
\midrule
VoxelMorph        & 1.94\sd{0.18} & 0.842\sd{0.02} & 0.735\sd{0.04} & 139.7 & 0.709\sd{0.09} & 0.0 \\
\quad + synth     & 1.91\sd{0.22}$^\dagger$ & \textbf{0.844}\sd{0.02} & 0.751\sd{0.03}$^\dagger$ & 0.0 & 0.716\sd{0.10}$^\dagger$ & 0.0 \\
\sep
MetaMorph         & 2.17\sd{0.32} & 0.827\sd{0.02} & 0.712\sd{0.04} & 101.9 & 0.689\sd{0.09} & 24.7 \\
\quad + synth     & 2.09\sd{0.37}$^\dagger$ & 0.831\sd{0.02}$^\dagger$ & 0.727\sd{0.03}$^\dagger$ & 55.6 & 0.699\sd{0.10}$^\dagger$ & 6.8 \\
\sep
\rowcolor{oursblue}
\textbf{UDeLA}    & 1.90\sd{0.18} & 0.834\sd{0.02} & 0.745\sd{0.03} & 0.0 & 0.713\sd{0.08} & 0.0 \\
\rowcolor{oursblue}
\quad + synth     & \textbf{1.88}\sd{0.20} & 0.842\sd{0.01}$^\dagger$ & \textbf{0.755}\sd{0.03}$^\dagger$ & 0.0 & \textbf{0.726}\sd{0.08}$^\dagger$ & $<0.1$ \\
\bottomrule
\end{tabular}
\end{table}

\begin{figure}[!b]
    \centering
    \includegraphics[width=\linewidth]{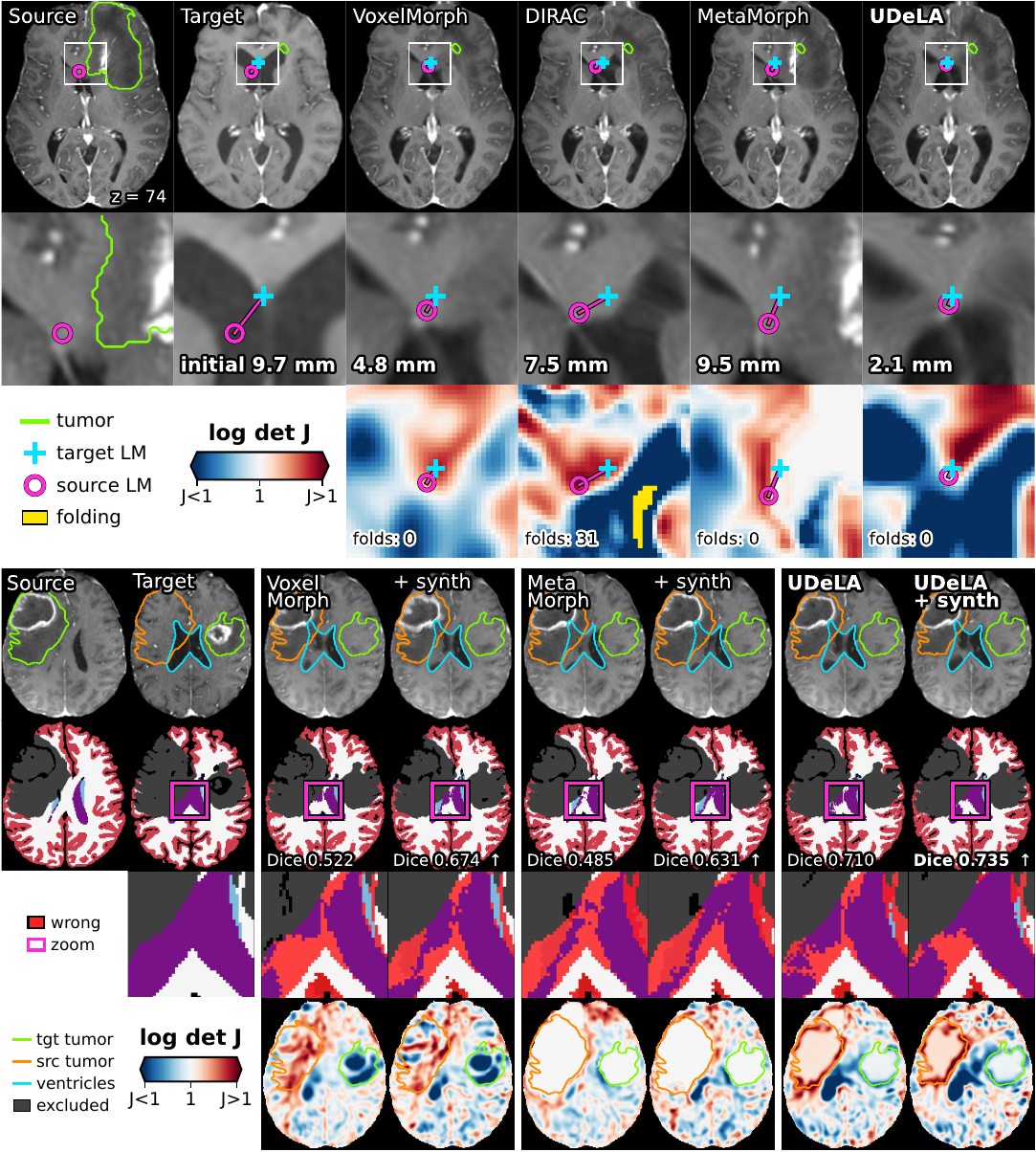}
    \caption{Qualitative evaluation of UDeLA and pathology-aware synthesis. Top: longitudinal BraTSReg alignment showing peritumoral landmark correspondence, landmark errors, and local log-Jacobian determinant maps. Bottom: OOD inter-subject alignment comparing real-only and synthesis-augmented (+\,synth) training, showing anatomical overlap, misaligned regions (red), ventricular alignment, and log-Jacobian determinant maps. Synthesis-augmented training improves anatomical Dice across all three methods, with UDeLA achieving the highest overlap.}
    \label{fig:landmarks}
\end{figure}

Fig.~\ref{fig:landmarks} further illustrates the strengths of UDeLA and the proposed generative model. For longitudinal alignment (top), UDeLA reduces the affine landmark error from $9.7$ to $2.1$\,mm without folding, whereas competing methods yield errors of $4.8$--$9.5$\,mm. For OOD inter-subject alignment (bottom), synthesis-augmented training improves anatomical Dice across all three models, with UDeLA improving from $0.710$ to $0.735$ and achieving the highest overlap. These results illustrate the complementary benefits of uncertainty-guided deformation learning and pathology-aware synthesis.

\section{Conclusion and Future Work}
In this paper, we introduced UDeLA, a probabilistic framework for learning diffeomorphic deformations under pathological appearance changes. By jointly modeling pathological appearance uncertainty and propagating surrounding anatomical motion, our framework constrains deformation estimation in regions of unreliable correspondence. To address the limited diversity of pathological imaging cohorts and their lack of explicit boundary uncertainty annotations, we developed an anatomy-aware generative model that captures variability in lesion morphology, mass effects, boundary ambiguity, and MRI contrast. Experiments demonstrate improved peritumoral correspondence with negligible folding and highlight the benefit of augmenting real training data with synthesized pathological image pairs.

Future work will focus on (i) extending the generative model to capture a broader spectrum of pathological appearance changes, including diverse lesion types, tissue loss, and structural abnormalities, and (ii) leveraging large-scale synthetic and real imaging data to develop a foundation model for deformation learning under heterogeneous pathological conditions.

\bibliographystyle{unsrt}
\bibliography{references}
\end{document}